\documentclass{article}
\usepackage{ijcai26}

\usepackage{times}
\usepackage{soul}
\usepackage{url}
\usepackage[hidelinks]{hyperref}
\usepackage[utf8]{inputenc}
\usepackage[small]{caption}
\usepackage{graphicx}
\usepackage{amsmath}
\usepackage{amsthm}
\usepackage{booktabs}
\usepackage{algorithm}
\usepackage{algorithmic}
\usepackage[switch]{lineno}

\title{\ITRAP: Image Transformation-Robust Adversarial Perturbation\\
for Deepfake Defense Through Reinforcement Learning}

\author{
Kihyun Seol$^1$
\and
TaeHyeon Jeong$^2$\and
Gyeongjin Kim$^2$\And
Sunggon Kim$^{2,\dagger}$\\
\affiliations
$^1$KAIST, Daejeon, Republic of Korea\\
$^2$SeoulTech, Seoul, Republic of Korea\\
\emails
seollab@kaist.ac.kr,
\{sweetburble, rudwls4977, sunggonkim\}@seoultech.ac.kr
}

\usepackage{bibentry}

\usepackage{tabularx}
\usepackage{amsmath}
\usepackage{braket}
\usepackage{amsfonts}
\usepackage{algorithm}
\usepackage{algorithmic}
\usepackage{booktabs}
\usepackage{graphicx}
\usepackage{textcomp}
\usepackage{xcolor}
\usepackage{tikz}
\usepackage{bm}
\usepackage{caption}
\usepackage{subcaption}
\usepackage{pifont,array} %
\usepackage{multicol}
\usepackage{multirow}
\usepackage{nccmath}
\usepackage{xurl}
\usepackage{xspace}
\usepackage{comment}
\usepackage{makecell}
\usepackage{colortbl }
\usepackage{amsmath}
\usepackage{mathtools}
\usepackage{tcolorbox}

\begin{document}

\definecolor{pred}{rgb}{0.7843, 0.0039, 0.3137}
\definecolor{dblue}{rgb}{0.0, 0.0, 1.0}
\definecolor{sorange}{rgb}{0.91, 0.45, 0.32}
\newcommand{\skim}[1]{{\color{sorange}{#1}}} %
\newcommand{\sys}[1]{{\color{brown}{#1}}} %
\newcommand{\manish}[1]{{\color{pred}{#1}}}
\newcommand{\ITRAP}{\texttt{IT-RAP}\xspace}

\maketitle
\begingroup\renewcommand\thefootnote{$\dagger$}\footnotetext{Corresponding author.}\endgroup

\begin{abstract}
    Adversarial perturbations that proactively defend against generative AI technologies, such as Deepfakes, often lose their effectiveness when subjected to common image transformations. 
    This is because existing schemes focus on perturbations in the spatial domain (i.e., pixel) while image transformation often targets both the spatial and frequency domains. 
    To overcome this, this paper presents Image Transformation-Robust Adversarial Perturbation (\ITRAP), a framework that learns a robust, multi-domain perturbation policy using Deep Reinforcement Learning (DRL).
    \ITRAP employs DRL to strategically allocate perturbations across a hybrid action space that includes both spatial and frequency domains.
    This allows the agent to discover optimal strategies for perturbation and improve robustness against image transformations.
    Our comprehensive experiments demonstrate that \ITRAP successfully disrupts deepfakes with an average success rate of 64.5\% across six conditions, including the no-transformation case.
    
\end{abstract}

\section{Introduction}

As generative AI technologies improve, their models are widely exploited for malicious purposes, which directly threatens privacy and security through the malicious generation of deepfake images and videos~\cite{juefei2022countering,gambin2024deepfakes,liu2025generative}. 
To address this, deepfake defense strategies have evolved into two primary directions: passive and proactive.
The passive strategy focuses on detecting modified data in images or videos~\cite{kim2025selfi,jang2025detecting}.
As the passive strategy is a post-hoc detection scheme, it cannot prevent misuse of generated data once it has been published or shared.
In contrast, the proactive strategy is widely adopted, as it focuses on disrupting deepfake image or video generation by applying subtle modifications known as perturbations~\cite{wang2022anti,van2023anti}.
While applied adversarial perturbations are initially invisible, these perturbations significantly distort any subsequent generated content, making it easily detectable by the human eye.
This allows the proactive strategy to prevent the misuse of manipulated content in advance.

\begin{figure}[t]
\centering
\includegraphics[width=0.9\columnwidth]{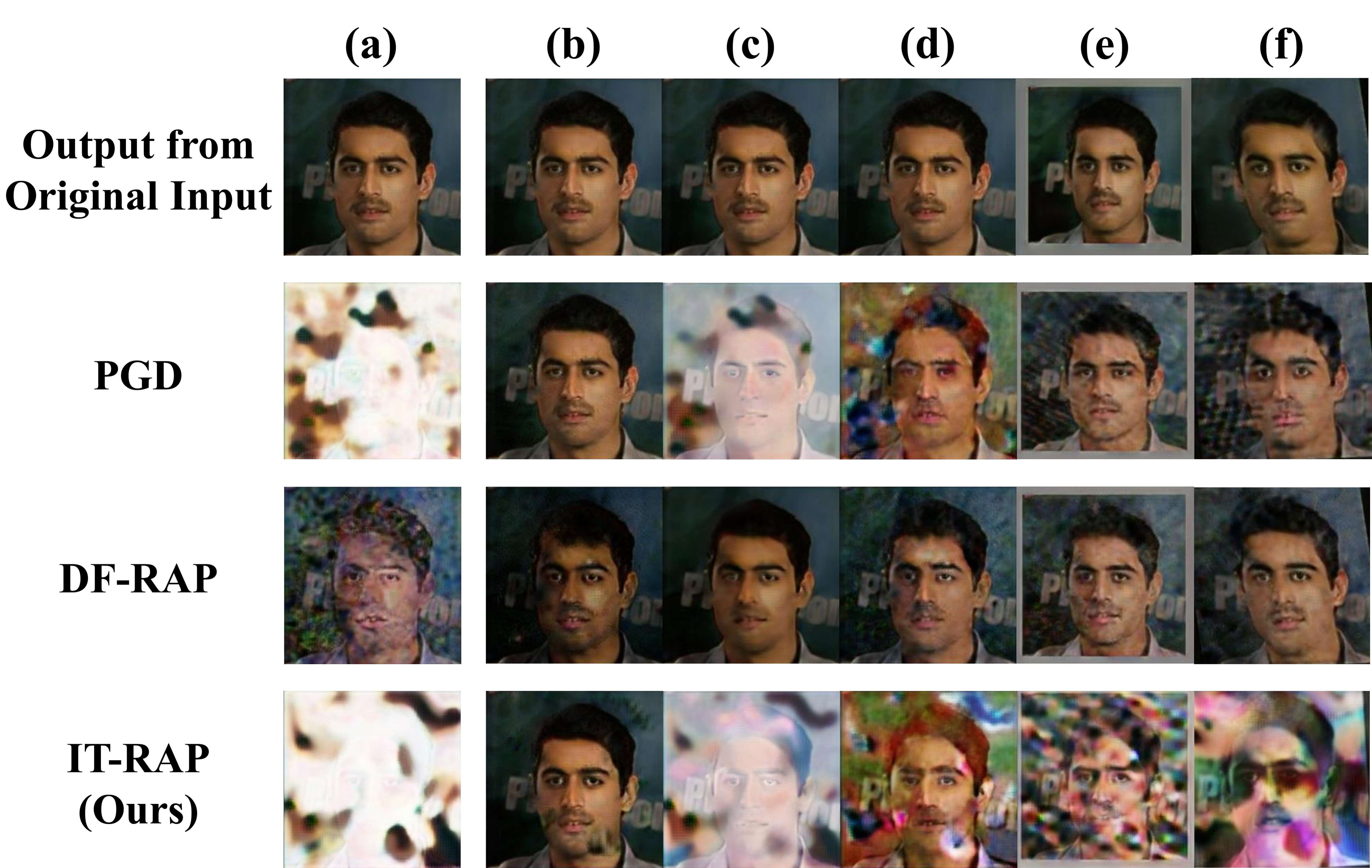}
\caption{Performance of three deepfake defense methods—PGD, DF-RAP, and our proposed \ITRAP—under various image transformations. The columns show results for: (a) w/o image transformation, (b) JPEG compression, (c) OpenCV denoising, (d) median smoothing, (e) resize \& padding, and (f) affine transformations (shear, shift, zoom, and rotation).}
\label{fig:figure1}
\vspace{-.5cm}
\end{figure}

To generate perturbations, gradient-based adversarial attacks, such as the Fast Gradient Sign Method (FGSM) and Projected Gradient Descent (PGD), are commonly used.
FGSM~\cite{goodfellow2014explaining} generates adversarial examples by applying a single-step perturbation in the direction of the sign of the gradient to maximize the loss of the model.
FGSM is computationally efficient, making it suitable for rapid adversarial example generation; however, its effectiveness is limited against highly robust deepfake models.
In contrast to single-step perturbation of FGSM, PGD~\cite{madry2017towards} is more robust as it iteratively applies small perturbations in multiple steps.
This makes PGD and its multiple-step variants more effective deepfake defense strategies, as they generate more robust perturbations.
This is particularly beneficial given that modern deepfake models are sophisticated~\cite{dong2018boosting,ruiz:20}.

Nonetheless, PGD also shows weakness against deepfake models in real-world scenarios where images are frequently transformed (i.e., JPEG compression, OpenCV denoising, and median smoothing)~\cite{qu:24}.
Figure~\ref{fig:figure1} shows the limited performance of PGD and DF-RAP~\cite{qu:24} (a variant of PGD specially optimized for JPEG compression) in real-world scenarios where images are under such transformations.
As shown in the figure, PGD does not generate disrupted images under several image transformations (b, c, d, e, f), in contrast to the output without image transformation (a) where the successful perturbation resulted in a white-filled, highly disrupted image.
This is due to two main limitations: 1) spatially restricted perturbations and 2) a lack of consideration for image transformation.

\noindent\textbf{Spatially restricted perturbations:} PGD applies perturbations directly to the spatial domain, which is the pixel space defined by position, color, and intensity.
However, some image transformations are performed in the frequency domain, an alternative representation obtained through a mathematical transformation (e.g., Fourier or Discrete Cosine Transform).
For example, JPEG compression is performed in the frequency domain by discarding some high-frequency information that is less visible to the human eye.
Therefore, perturbations applied only in the spatial domain may lose effectiveness after frequency-domain image transformation, allowing for successful deepfake generation.

\noindent\textbf{Weakness to image transformations:} PGD generates perturbations by maximizing the loss on perturbed inputs, without considering image transformations during the attack process. While this method can be extended to handle transformations (e.g., DF-RAP for JPEG image compression) by training on an extensive dataset of transformed images, the resulting model is only robust to the specific transformations included in that dataset.
Therefore, in a realistic scenario where multiple image transformation methods exist, this approach leads to significant overhead, as it requires generating a unique dataset and training a separate model for each type of transformation.

To address this limitation, this paper proposes Image Transformation-Robust Adversarial Perturbation (\ITRAP), a reinforcement learning (RL)-based strategy for generating robust adversarial perturbations against various image transformation methods with a single, unified model.
To do this, \ITRAP: 1) considers both spatial and frequency domains to dynamically select the most effective perturbation approach to generate robust perturbations against frequency-based image transformations, and 2) employs a single RL model. 
This single model, trained for various image transformations with a unified reward function, can reduce the complexity of creating and optimizing a separate model for each method.
Our evaluation shows \ITRAP significantly improves performance compared to PGD and the state-of-the-art (SOTA) scheme DF-RAP, by up to 126.80\% and 378.1\%, respectively, based on L2 error improvement.
In terms of attack success rate, \ITRAP shows an average ASR of 64.5\% (across six conditions, including the no-transformation case), which is higher than those of PGD (57.29\%) and DF-RAP (55.5\%).
\section{Related Work}    
\begin{figure}[ht]
\centering
\includegraphics[width=.90\columnwidth]{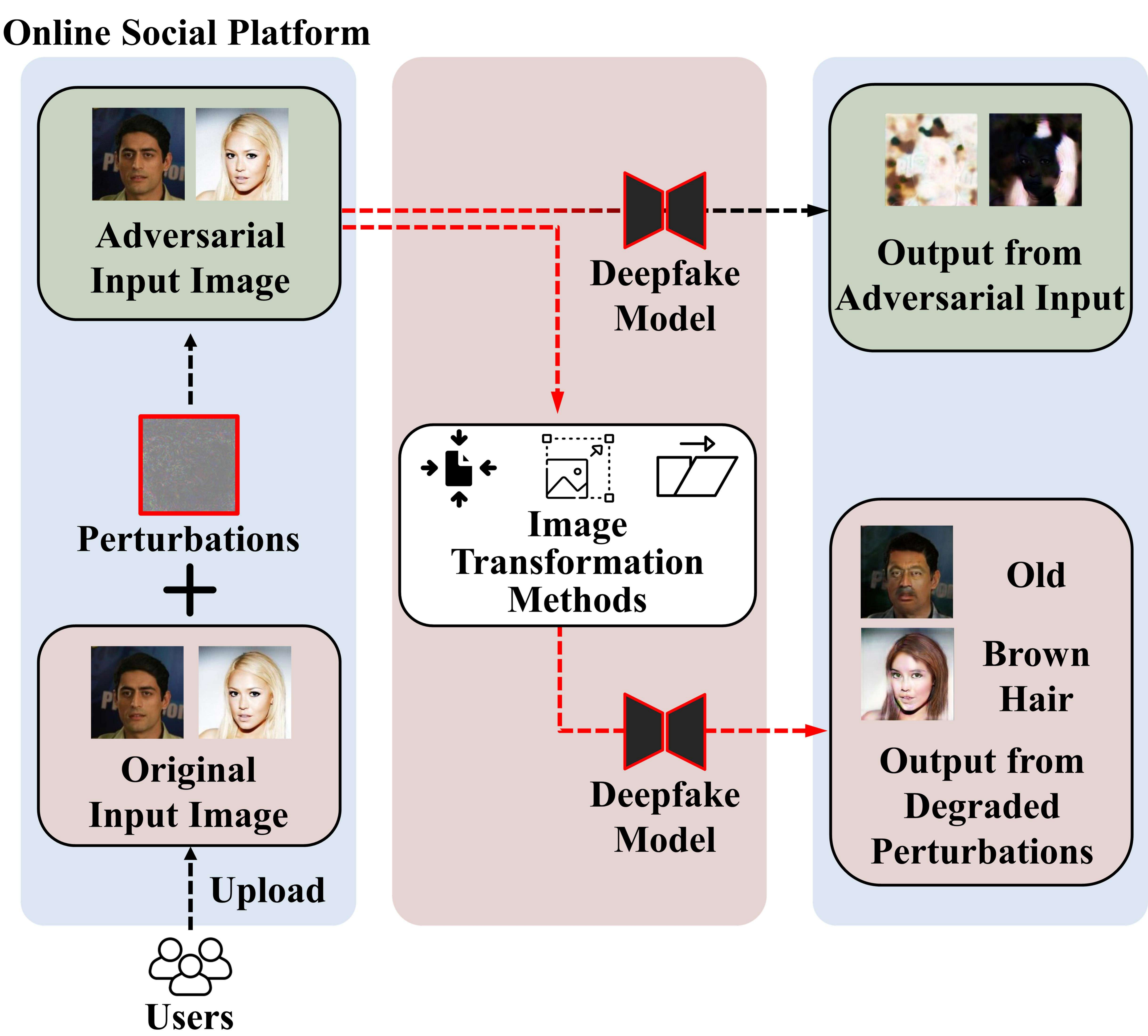}
\caption{Adversarial perturbation procedure with and without image transformations.}
\label{fig:deepfake_process}
\vspace{-.3cm}
\end{figure}

Adversarial perturbations can proactively disrupt the generation of deepfakes from facial images, as illustrated in Figure~\ref{fig:deepfake_process}.
The critical challenge, however, is that these perturbations are easily compromised by image transformations, which degrade their defensive capabilities. 
To overcome this, several studies have focused on mitigating this degradation and improving the robustness of such perturbations.

\subsection{Trends in Robust Adversarial Perturbations}
\noindent\textbf{Low Frequency Robustness: }\cite{guo2018low,sharma:19,yin2019fourier,liu2019geometry} have explored applying perturbations in the frequency domain to improve the robustness and efficiency of adversarial attacks.
These works demonstrate that restricting perturbations to low-frequency components can enhance robustness not only to image transformations but also to adversarial training models~\cite{sharma:19,yin2019fourier}.

\noindent\textbf{Perturbation across Various Subbands: }\cite{anshumaan2020wavetransform} highlights that simultaneously perturbing all frequency subbands yields the most effective attacks in terms of fooling the classifier with high success rates.

\noindent\textbf{Spatial Attack: }\cite{ruiz:20,dong2023restricted} employ a PGD-based attack in the spatial domain without operating in the frequency domain, and thus remain vulnerable to simple image transformations such as Gaussian blur.

\noindent\textbf{Hybrid Attack: }\cite{jia:22} proposes a hybrid adversarial attack that combines spatial domain PGD with Discrete Cosine Transform (DCT)-based frequency domain perturbations across all frequency bands, achieving superior transferability and the highest attack success rates.

\noindent\textbf{Compression Sensitivity: }\cite{qu:24} points out that adversarial perturbations can be degraded by lossy compression during uploads to online social networks (OSNs), significantly reducing the protective effect in such environments.

\begin{table}[htbp]
\centering
\footnotesize
\begin{tabular}{c|c|c|c}
\hline
\textbf{Study} & \textbf{SD} & \textbf{TFB} & \textbf{RIT} \\
\hline
\textit{Guo et al.}~\citeyear{guo2018low} & $ \times $ & Low & \checkmark \\
\textit{Sharma et al.}~\citeyear{sharma:19} & $ \times $ & Low & \checkmark \\
\textit{Yin et al.}~\citeyear{yin2019fourier} & $ \times $ & Low, High & $ \times $ \\
\textit{Liu et al.}~\citeyear{liu2019geometry} & $ \times $ & Low & $ \times $ \\
\textit{Segalis et al.}~\citeyear{segalis2020ogan} & \checkmark & $ \times $ & $ \times $ \\
\textit{Anshumaan et al.}~\citeyear{anshumaan2020wavetransform} & $ \times $ & All & $ \times $ \\
\textit{Shamsabadi et al.}~\citeyear{shamsabadi2020colorfool} & \checkmark & $ \times $ & \checkmark \\
\textit{Ruiz et al.}~\citeyear{ruiz:20} & \checkmark &  $ \times $ & $ \times $ \\
\textit{Jia et al.}~\citeyear{jia:22} & \checkmark & All & $ \times $ \\
\textit{Dong et al.}~\citeyear{dong2023restricted} & \checkmark &  $ \times $ & $ \times $\\
\textit{Qu et al.}~\citeyear{qu:24} & \checkmark &  $ \times $ &\checkmark \\
\hline
\end{tabular}
\caption{
Overview of adversarial attack studies (\textbf{SD}: Spatial Domain perturbation,
\textbf{TFB}: Targeted Frequency Band(s),
\textbf{RIT}: Robustness to Image Transformations).
}
\label{tab:freq_robust_summary}
\vspace{-.5cm}
\end{table}

\subsection{Target Deepfake Model}
Deepfakes can be categorized into four types: \textbf{entire face synthesis}, \textbf{reenactment} (facial expressions), \textbf{face-swapping}, and \textbf{facial attribute manipulation}~\cite{seow2022comprehensive,nguyen2024deepfake}.
Entire face synthesis generates fake images without a target image, meaning the output subject does not exist in the real world.
Meanwhile, reenactment transfers facial expressions from a source to a target subject, while face-swapping switches their faces.
Lastly, facial attribute manipulation modifies attributes such as gender, age, and hairstyles.
We focus on facial attribute manipulation because it enables subtle and realistic edits while preserving identity, which challenges existing models to detect and defend~\cite{majumdar2019evading,akhtar2023deepfakes}.
For facial attribute manipulation, Generative Adversarial Networks (GANs) are often preferred, while diffusion models are widely adopted for face synthesis, reenactment, and face-swapping. This is because GANs can leverage disentangled representations to make precise, targeted edits without distorting unrelated areas~\cite{kim2022diffusionclip,parihar2025attribute}.

GAN~\cite{goodfellow2014generative} consists of two competing networks: a generator and a discriminator.
The generator creates a manipulated image conditioned on a target attribute, while the discriminator learns to distinguish it from a real image.
This process drives the generator to produce outputs with high realism.
Among the many GAN variants, we selected StarGAN~\cite{choi2018stargan} and AttGAN~\cite{he2019attgan}. StarGAN is a foundational model for multi-domain attribute manipulation that performs image-to-image translation with a single generator and discriminator.
AttGAN enhances this process by employing reconstruction constraints to modify only target attributes while preserving other details.
Building on extensive prior work~\cite{wang2022anti,qu:24,nadimpalli2024proactive} focused on disrupting attribute manipulation in StarGAN and AttGAN, this paper further evaluates the robustness of these approaches against various image transformations.

\section{Design and Implementation}

\begin{figure}[htbp]
\centering
\includegraphics[width=1.0\columnwidth]{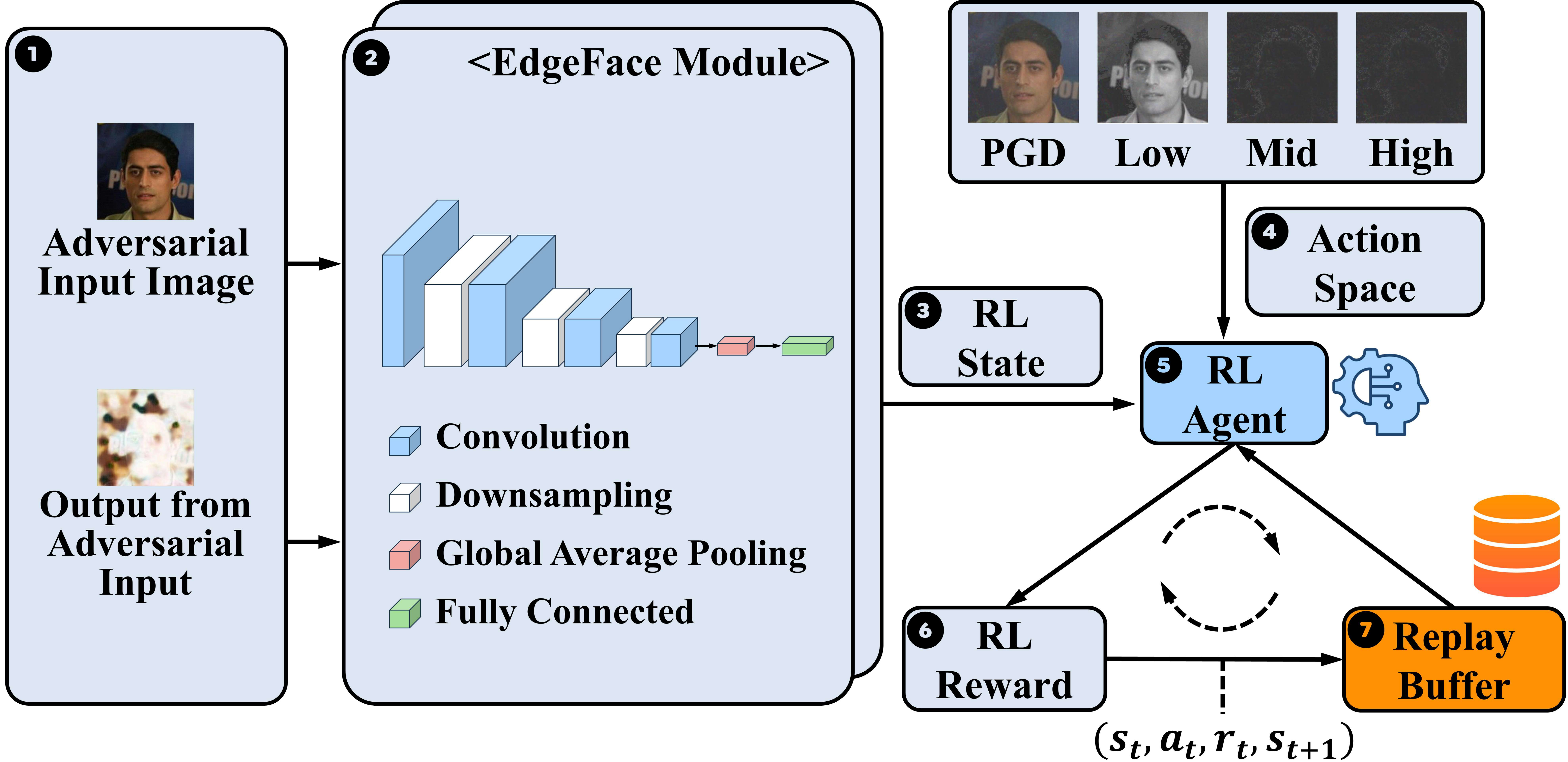}
\caption{Overview of \ITRAP}
\label{fig: overview_IT_RAP}
\end{figure}

\subsection{Overview of \ITRAP}
Figure~\ref{fig: overview_IT_RAP} shows the overview of \ITRAP. 
Two images are used to define the state: the adversarial input image, which is obtained by applying a perturbation to the original input, and its corresponding output generated by the deepfake model. 
Each of these images is fed into the EdgeFace module (\ding{182}).
This module produces a 512-dimensional feature vector per image (\ding{183}), leading to a 1,024-dimensional RL state when two images are considered (\ding{184}).
The action space consists of four actions: PGD (based on spatial domain attack), low, mid, and high frequency perturbations (\ding{185}). 
The RL state and action space are then provided to the RL agent (\ding{186}).
The RL agent selects an action based on each RL state and computes a reward accordingly (\ding{187}).
Finally, the transition tuple is stored in the replay buffer (\ding{188}). 
Transitions can later be sampled to update the policy.

\subsection{RL Design of \ITRAP}
The RL design in \ITRAP is inspired by Rainbow~\cite{hessel2018rainbow}, which integrates \textbf{Dueling Network}, \textbf{Prioritized Experience Replay (PER)}, \textbf{Noisy Networks}, and \textbf{Categorical Distributional RL}.

\subsubsection{RL States}
\ITRAP adopts EdgeFace~\cite{george2024edgeface} as the primary feature extractor to define the RL state.
This module produces a 512-dimensional feature vector per image, resulting in a 1,024-dimensional state by concatenating the feature vectors of the adversarial input $\tilde{x}$ and its generated output $G(\tilde{x})$. The original input $x$ and its output $G(x)$ are excluded from the state representation as they remain static throughout the optimization process. This compact representation is intended to enhance training stability compared to utilizing larger architectures like VGG19 or ResNet50, which would increase the state dimensions to 131,072 and 524,288, respectively.

\subsubsection{RL Actions} 
\ITRAP defines four actions including a spatial domain perturbation (PGD) and three frequency domain actions targeting the low, mid, and high frequency bands.
As Figure~\ref{fig: overview_IT_RAP} illustrates, the RL agent receives a 1,024-dimensional state vector and selects an action $a^{(t)} \in \mathcal{A}$.
\ITRAP begins the process by initializing the adversarial image $\tilde{x}^{(0)}$ using a spatial perturbation $\delta^{(0)}$ sampled from a uniform distribution:

\begin{equation}
\tilde{x}^{(0)} = x + \delta^{(0)}, \quad \delta^{(0)} \sim \mathcal{U}(-\epsilon_0, \epsilon_0)
\end{equation} 
In each episode defined by a single image and facial attribute vector, the agent iteratively updates the adversarial image over a maximum of $T=20$ steps ($t \in \{1, \dots, T\}$). For each step, the transition $\tilde{x}^{(t-1)} \to \tilde{x}^{(t)}$ is determined by an operator $f$ based on the selected action $a^{(t)}$:

\begin{equation} \tilde{x}^{(t)} = f_{a^{(t)}} \left( \tilde{x}^{(t-1)} \right) \end{equation}
The operator $f$ is guided by the gradient of the generator loss $\mathcal{L}_{\text{gen}}$, which measures the deviation between the outputs $G(x)$ and $G(\tilde{x}^{(t-1)})$ produced by a pre-trained generator $G$ conditioned on facial attribute vector $c$:

\begin{equation}
\mathcal{L}_{\text{gen}}(\tilde{x}^{(t-1)}) = \| G(\tilde{x}^{(t-1)}, c) - G(x, c) \|_2^2
\end{equation}

\vspace{0.5em}

\textbf{(i) Spatial Domain Action } Updating the current adversarial image $\tilde{x}^{(t-1)}$ involves calculating a step-wise perturbation $\Delta \delta_{\text{spatial}}^{(t)}$. 
Using a step size $\alpha$ = 0.01, the update is defined as:

\begin{equation}
    \begin{aligned}
        & \Delta \delta_{\text{spatial}}^{(t)} = \alpha \cdot \operatorname{sign}(\nabla_{\tilde{x}^{(t-1)}} \mathcal{L}_{\text{gen}}(\tilde{x}^{(t-1)}) ) \\
        & \tilde{x}^{(t)} = \Pi_{\mathcal{B}_\epsilon(x)}\left( \tilde{x}^{(t-1)} + \Delta \delta_{\text{spatial}}^{(t)} \right)
    \end{aligned}
\end{equation}
where $\Pi_{\mathcal{B}_\epsilon(x)}$ projects the adversarial image onto the $L_\infty$-ball of radius $\epsilon=0.05$ centered at the original image $x$.

\vspace{0.5em}

\textbf{(ii) Frequency Domain Actions } 
To target specific frequencies, binary mask $M_a \in \{0,1\}^{H \times W}$ is defined by the normalized radial distance $d(i, j)$ from the DC component:

\begin{equation} 
    d(i, j) = \frac{\sqrt{i^2 + j^2}}{\sqrt{(H-1)^2 + (W-1)^2}} 
\end{equation}
The range of $d(i, j)$ is divided into three concentric regions $\mathcal{I}_a$ (low, mid, high frequencies).
For optimal band selection, $M_a$ is set to 1 if $d(i, j) \in \mathcal{I}_a$ and 0 otherwise.
Let $\mathcal{F}$ and $\mathcal{F}^{-1}$ denote the 2D DCT and its inverse, mapping the image between spatial and frequency domains.
The update process is defined as follows, with step size $\beta=0.01$ and $\eta_{\text{freq}}^{(t)}$ representing the perturbation in the frequency domain:

\begin{equation}
    \begin{aligned}
        &\Delta \eta_{\text{freq}}^{(t)} = \beta \cdot M_a \odot \operatorname{sign}\!\left( \nabla_{\eta_{\text{freq}}} \mathcal{L}_{\text{gen}}\left(\tilde{x}^{(t-1)} \right) \right) \\
        &\tilde{x}^{(t)} = \mathcal{F}^{-1}\left( \mathcal{F}(x) + \Pi_{\mathcal{B}_\rho} \left( \eta_{\text{freq}}^{(t-1)} + \Delta \eta_{\text{freq}}^{(t)} \right) \right)
    \end{aligned}
\end{equation}
where $\Pi_{\mathcal{B}_\rho}$ projects the frequency perturbation onto the $L_\infty$-ball of radius $\rho$. The $M_a$ masks the gradient to constrain updates to the selected frequencies.

\subsubsection{RL Reward}
The effectiveness and imperceptibility of a perturbation are in a trade-off.
Thus, both should be considered in the reward function for the RL agent to select the optimal action in a given state.

\ITRAP defines the total reward $R_{\text{total}}$ as a weighted sum of two objectives:
\begin{equation}
R_{\text{total}} = \lambda R_{\text{effect}} + (1 - \lambda) R_{\text{impercept}}
\end{equation}
In this equation, $R_{\text{effect}}$ measures the effectiveness of perturbation against image transformations, while $R_{\text{impercept}}$ measures its visual imperceptibility.
The hyperparameter $\lambda \in [0, 1]$ balances the trade-off between these two objectives.
Increasing $\lambda$ steers the agent toward effectiveness, whereas decreasing it prioritizes imperceptibility. An ablation study with $\lambda$ varying from 0.4 to 0.7 identified 0.5 as the optimal point.

\textbf{(i) Perturbation Effectiveness Reward } 
To evaluate the robustness of the adversarial perturbation $\delta$ in disrupting deepfake generation under image transformations, \ITRAP compares the outputs $G(x)$ and $G(\tilde{x})$ produced under a common attribute condition.
In each of the 20 steps within an episode, the iteratively updated adversarial input image undergoes image transformations to enhance its robustness.
\vspace{-.2cm}

\begin{align}
R_{\text{effect}} = \Big( 
\theta_1 \cdot \| G(x) - G(\mathcal{T}(\tilde{x})) \|_1 \nonumber \\
+ \theta_2 \cdot \| G(x) - G(\mathcal{T}(\tilde{x})) \|_2^2 \nonumber \\
+ \theta_3 \cdot \text{LPIPS}(G(x), G(\mathcal{T}(\tilde{x}))) \Big)
\label{eq:effect}
\end{align}
In this equation, $\mathcal{T}$ denotes various image transformations applied to adversarial inputs. 
Integrating $\mathcal{T}$ directly into the reward allows the RL policy to maintain attack effectiveness under these transformations. Unlike static optimization approaches such as EOT-PGD~\cite{athalye2018synthesizing}, which optimize perturbations over stochastic input transformations, \ITRAP learns a step-wise attack selection policy.
$\theta_1$, $\theta_2$, and $\theta_3$ are normalization hyperparameters used to balance the scales of each component, and LPIPS~\cite{zhang2018unreasonable} is a learned perceptual similarity metric.
LPIPS captures the perceptual similarity by comparing deep feature representations of $G(x)$ and $G(\tilde{x})$ extracted from a pre-trained network.
Higher LPIPS values indicate lower perceptual similarity, thus serving as a measure of how much the output has visually deviated.

\textbf{(ii) Perturbation Imperceptibility Reward } 
To ensure that the adversarial input $\tilde{x}$ remains visually similar to the original input $x$, \ITRAP uses three standard perceptual similarity metrics: Peak Signal-to-Noise Ratio (PSNR), Structural Similarity Index Measure (SSIM), and LPIPS.
PSNR measures pixel-wise fidelity, which quantifies how accurately the adversarial image replicates the original, using the Mean Squared Error (MSE).
The Structural Similarity Index Measure (SSIM) evaluates perceptual similarity by incorporating luminance, contrast, and structural information between $x$ and $\tilde{x}$, with scores ranging from 0 to 1, closer to 1 indicating higher imperceptibility~\cite{wang2004image}.

\begin{equation}
\begin{aligned}
R_{\text{impercept}} =\ & \omega_1 \cdot \text{PSNR}(x, \tilde{x}) + \omega_2 \cdot \text{SSIM}(x, \tilde{x}) \\
&+ \omega_3 \cdot \left(1 - \text{LPIPS}(x, \tilde{x})\right)
\end{aligned}
\end{equation}
To reward better perceptual similarity (i.e., lower LPIPS), the LPIPS-based component is defined as \( 1 - \text{LPIPS}(x, \tilde{x}) \).
Normalization hyperparameters $\omega_1$, $\omega_2$, and $\omega_3$ then weight each component to balance their respective scales.
\section{Evaluation}

\subsection{\ITRAP Training Setup and Reward Trends}
We evaluated the performance of adversarial attacks against StarGAN and AttGAN using the CelebA~\cite{liu2015deep} and MAAD-Face~\cite{terhorst2021maad} datasets.
CelebA is a dataset containing 200,000 celebrity images, each annotated with 40 binary facial attributes.
MAAD-Face is an improved dataset that provides more abundant and accurate attribute annotations than CelebA.
This dataset is built upon the VGGFace2 database and includes over 3.3 million face images, each with 47 different binary soft-biometric attributes.
We randomly sampled 500 images from each of the CelebA and MAAD-Face datasets for RL training.
These 500 images were used to train the RL agent against both target models, StarGAN and AttGAN. Given 500 images and five attributes (e.g., gender, age, black hair, blond hair, and brown hair) per image, the training consisted of 2,500 episodes in total. 
After training, we performed inference on 100 unseen images using the pre-trained RL agent’s weights. This enables efficient inference by directly selecting the action with a learned policy, avoiding unnecessary overhead in prior iterative approaches. The inference time was reduced by approximately 24.4\% compared to DF-RAP.

\begin{figure}[!b]
    \centering
    \begin{subfigure}[t]{1.0\linewidth}
        \centering
        \includegraphics[width=\linewidth]{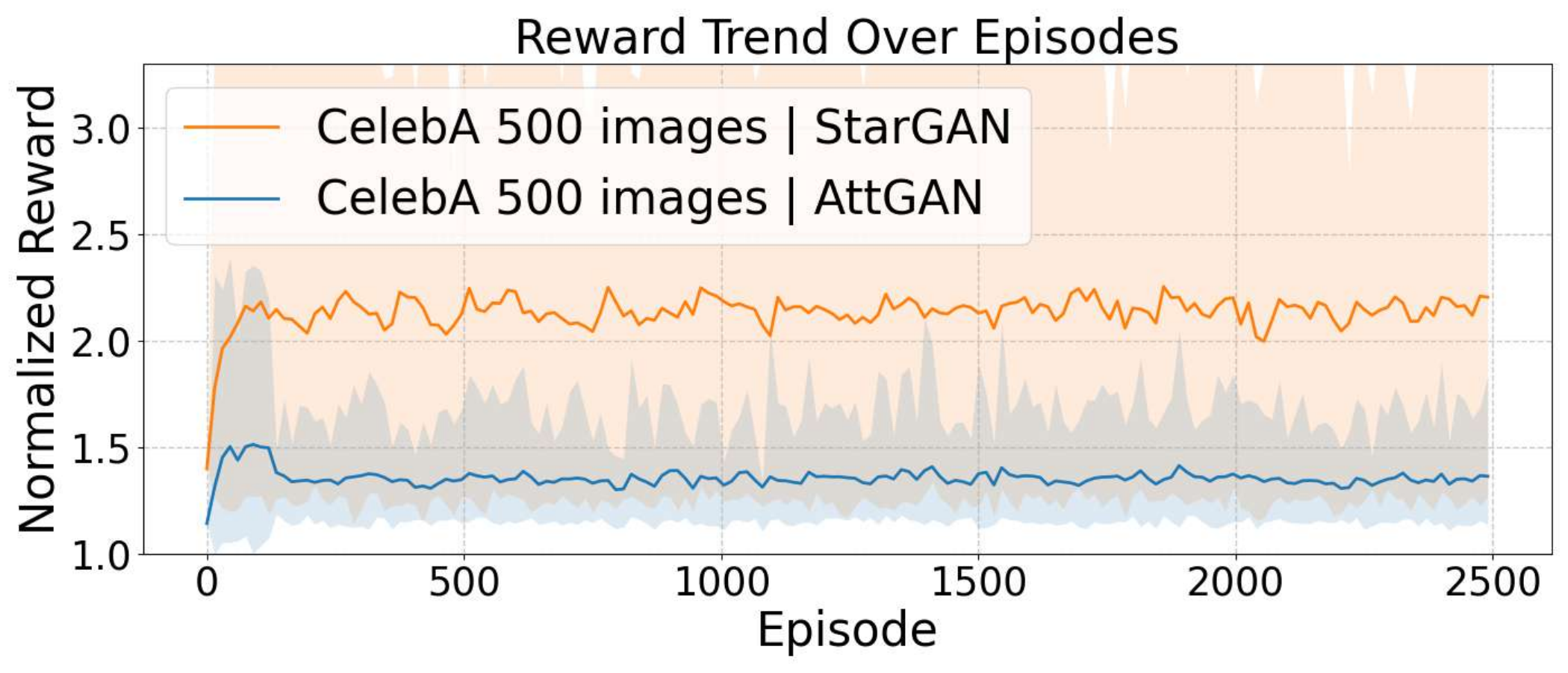}
        \caption{CelebA dataset (StarGAN vs. AttGAN)}
        \vspace{0.2cm}
        \label{fig: CelebA_RL_trend}
    \end{subfigure}
    
    \begin{subfigure}[t]{1.0\linewidth}
        \centering
        \includegraphics[width=\linewidth]{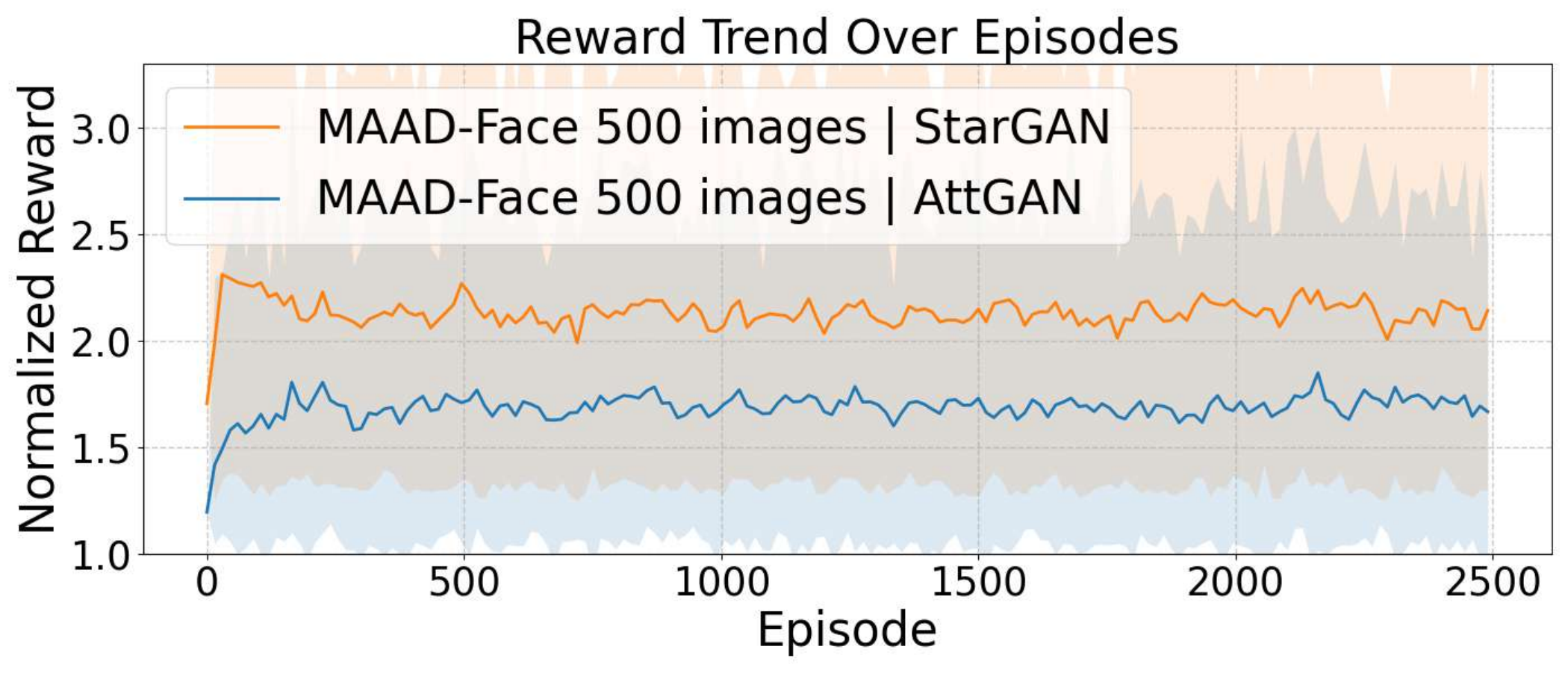}
        \caption{MAAD-Face dataset (StarGAN vs. AttGAN)}
        \label{fig: MAAD_RL_trend}
    \end{subfigure}
    \caption{\ITRAP training rewards comparison.}
    \label{fig: RL_trend_subfigure}
\vspace{-.3cm}
\end{figure}

Figure~\ref{fig: RL_trend_subfigure} shows the normalized reward trend of \ITRAP over 2,500 episodes, smoothed by an exponential moving average. In both Figures~\ref{fig: CelebA_RL_trend} and~\ref{fig: MAAD_RL_trend}, the normalized rewards exhibit an upward trend and stable convergence. Notably, StarGAN achieves consistently higher rewards than AttGAN across both datasets. This suggests that AttGAN constrains the modifications strictly to target attributes, resulting in a lower $R_{\text{effect}}$ value compared to StarGAN.

\begin{table*}[!h]
\centering
\resizebox{\textwidth}{!}{
\renewcommand{\arraystretch}{0.75}
\footnotesize
\begin{tabular}{clc|cccccc} 
\hline
\textbf{Approach} & \textbf{Metric} & \makecell{\textbf{w/o} \\ \textbf{Image Trans.}} & \makecell{\textbf{JPEG} \\ \textbf{Compression}} & \makecell{\textbf{OpenCV} \\ \textbf{Denoiser}} & \makecell{\textbf{Median} \\ \textbf{Smoothing}} & \makecell{\textbf{Resize} \\ \textbf{\& Padding}} & \makecell{\textbf{Affine} \\ \textbf{Trans.}} & \makecell{\textbf{Image Trans.} \\ \textbf{Avg.}\textsuperscript{†}} \\
\hline
    \multicolumn{9}{>{\columncolor[gray]{0.75}}c}{\textit{CelebA dataset \& StarGAN model}} \\
    \multirow{3}{*}{PGD} 
      & L1 Error & 1.0679 & 0.0424 & 0.2961 & 0.2793 & 0.1803 & 0.2760 & 0.2148  \\
      & L2 Error & 1.3661 & 0.0051 & 0.1960 & 0.1386 & 0.0725 & 0.1751 & 0.1175 \\
      & ASR & \textbf{100\%} & 1\% & 59\% & 99\% & 45\% & 68\% & 54.4\% \\
  \cline{1-9}
   \multirow{3}{*}{DF-RAP} 
      & L1 Error & 0.4352 & \textbf{0.3303} & 0.1047 & 0.1450 & 0.1262 & 0.1658 & 0.1744 \\
      & L2 Error & 0.2927 & \textbf{0.1880} & 0.0258 & 0.0430 & 0.0367 & 0.0678 & 0.0723 \\
      & ASR & \textbf{100\%} & \textbf{93\%} & 10\% & 34\% & 20\% & 34\% & 38.2\% \\
  \cline{1-9}
    \multirow{3}{*}{\makecell{\ITRAP \\ (Ours)}} 
      & L1 Error & \textbf{1.0832} & 0.0761 & \textbf{0.3472} & \textbf{0.2860} & \textbf{0.1871} & \textbf{0.2867} & \textbf{0.2366} \\
      & L2 Error & \textbf{1.3994} & 0.0177 & \textbf{0.2393} & \textbf{0.1453} & \textbf{0.0781} & \textbf{0.1846} & \textbf{0.1330} \\
      & ASR & \textbf{100\%} & 11\% & \textbf{76\%} & \textbf{100\%} & \textbf{49\%} & \textbf{70\%} & \textbf{61.2\%} \\
  \cline{1-9}
    \multicolumn{9}{>{\columncolor[gray]{0.75}}c}{\textit{CelebA dataset \& AttGAN model}} \\
    \multirow{3}{*}{PGD} 
      & L1 Error & 0.4272 & 0.2513 & 0.0688 & 0.2500 & 0.0315 & 0.0662 & 0.1336 \\
      & L2 Error & 0.3711 & 0.1569 & 0.0153 & 0.1577 & 0.0038 & 0.0336 & 0.0735 \\
      & ASR & \textbf{100\%} & 92\% & 4\% & 92\% & 0\% & 8\% & 39.2\% \\
  \cline{1-9}
    \multirow{3}{*}{DF-RAP} 
      & L1 Error & 0.4216 & 0.4094 & 0.0968 & 0.3573 & 0.0543 & \textbf{0.1007} & 0.2037 \\
      & L2 Error & 0.3590 & 0.3427 & 0.0310 & 0.2793 & 0.0098 & 0.0481 & 0.1422 \\
      & ASR & \textbf{100\%} & \textbf{100\%} & 21\% & \textbf{100\%} & 1\% & \textbf{14\%} & 47.2\% \\
  \cline{1-9}
    \multirow{3}{*}{\makecell{\ITRAP \\ (Ours)}} 
      & L1 Error & \textbf{0.5610} & \textbf{0.4257} & \textbf{0.1154} & \textbf{0.4068} & \textbf{0.0545} & 0.0944 & \textbf{0.2194} \\
      & L2 Error & \textbf{0.5717} & \textbf{0.3747} & \textbf{0.0472} & \textbf{0.3514} & \textbf{0.0115} & \textbf{0.0485} & \textbf{0.1667} \\
      & ASR & \textbf{100\%} & \textbf{100\%} & \textbf{26\%} & \textbf{100\%} & \textbf{3\%} & 10\% & \textbf{47.8\%} \\
\hline
    \multicolumn{9}{>{\columncolor[gray]{0.75}}c}{\textit{MAAD-Face dataset \& StarGAN model}} \\
      \multirow{3}{*}{PGD} 
      & L1 Error & 1.0864 & 0.0554 & 0.2818 & 0.2941 & 0.1623 & 0.2814 & 0.2150 \\
      & L2 Error & 1.3903 & 0.0078 & 0.1475 & 0.1455 & 0.0604 & 0.1859 & 0.1094 \\
      & ASR & \textbf{100\%} & 1\% & 73\% & \textbf{100\%} & 43\% & 71\% & 57.6\% \\
  \cline{1-9}
    \multirow{3}{*}{DF-RAP} 
      & L1 Error & 0.4498 & \textbf{0.4118} & 0.1207 & 0.1744 & 0.1609 & 0.1960 & 0.2128 \\
      & L2 Error & 0.3067 & \textbf{0.2680} & 0.0393 & 0.0644 & 0.0572 & 0.0834 & 0.1025 \\
      & ASR & \textbf{100\%} & \textbf{99\%} & 26\% & 52\% & 41\% & 56\% & 54.8\% \\
  \cline{1-9}
   \multirow{3}{*}{\makecell{\ITRAP \\ (Ours)}} 
      & L1 Error & \textbf{1.0917} & 0.1402 & \textbf{0.4041} & \textbf{0.2965} & \textbf{0.2016} & \textbf{0.3238} & \textbf{0.2732} \\
      & L2 Error & \textbf{1.3988} & 0.0469 & \textbf{0.2804} & \textbf{0.1524} & \textbf{0.0875} & \textbf{0.2257} & \textbf{0.1586} \\
      & ASR & \textbf{100\%} & 34\% & \textbf{93\%} & 99\% & \textbf{56\%} & \textbf{82\%} & \textbf{72.8\%} \\
  \cline{1-9}
  \multicolumn{9}{>{\columncolor[gray]{0.75}}c}{\textit{MAAD-Face dataset \& AttGAN model}} \\
    \multirow{3}{*}{PGD} 
      & L1 Error & 0.6532 & 0.4429 & 0.0865 & 0.4286 & 0.0541 & 0.1026 & 0.2229 \\
      & L2 Error & 0.6916 & 0.3651 & 0.0219 & 0.3499 & 0.0095 & 0.0559 & 0.1605 \\
      & ASR & \textbf{100\%} & \textbf{100\%} & 7\% & \textbf{100\%} & 1\% & 11\% & 43.8\% \\
  \cline{1-9}
   \multirow{3}{*}{DF-RAP} 
      & L1 Error & 0.4819 & 0.4680 & 0.0973 & 0.4227 & \textbf{0.0689} & 0.1085 & 0.2331 \\
      & L2 Error & 0.4239 & 0.4052 & 0.0276 & 0.3488 & \textbf{0.0149} & 0.0449 & 0.1683 \\
      & ASR & \textbf{100\%} & \textbf{100\%} & 12\% & \textbf{100\%} & 2\% & \textbf{17\%} & 46.2\% \\
  \cline{1-9}
   \multirow{3}{*}{\makecell{\ITRAP \\ (Ours)}} 
      & L1 Error & \textbf{0.6899} & \textbf{0.5422} & \textbf{0.1102} & \textbf{0.5221} & 0.0668 & \textbf{0.1270} & \textbf{0.2737} \\
      & L2 Error & \textbf{0.7205} & \textbf{0.4869} & \textbf{0.0364} & \textbf{0.4600} & 0.0137 & \textbf{0.0681} & \textbf{0.2130} \\
      & ASR & \textbf{100\%} & \textbf{100\%} & \textbf{21\%} & \textbf{100\%} & \textbf{3\%} & 15\% & \textbf{47.8\%} \\
\hline
\end{tabular}
}
\captionsetup{justification=centering, singlelinecheck=false}
\caption{
Comparison of PGD, DF-RAP, and \ITRAP (L1/L2 Error and ASR $\uparrow$).\\
\footnotesize \textsuperscript{†}~Average over five methods: JPEG Compression, OpenCV Denoiser, Median Smoothing, Resize \& Padding, and Affine Trans.
}
\vspace{-0.3cm}
\label{tab:comparison_table_effectiveness}
\end{table*}
\vspace{-0.2cm}

\subsection{Effectiveness Evaluation}
We evaluate the effectiveness of adversarial perturbations using three methods: \ITRAP, our proposed RL-based scheme; PGD, a spatial-domain-only attack; and DF-RAP, a SOTA scheme that extends PGD by optimizing the attack robustness specifically against JPEG compression.
For each target model, we use the same set of 100 images for all methods to measure the deviation between the outputs from original and adversarial inputs using three metrics: $L_1$, $L_2$, and Attack Success Rate (ASR).
ASR is the proportion of samples where the $L_2$ output deviation exceeds a perceptual distortion threshold of $\tau = 0.05$.

\subsubsection{Overall Result}
\begin{figure*}[!h]
\centering
    \begin{subfigure}[t]{0.45\textwidth}
        \centering
        \includegraphics[width=\linewidth]{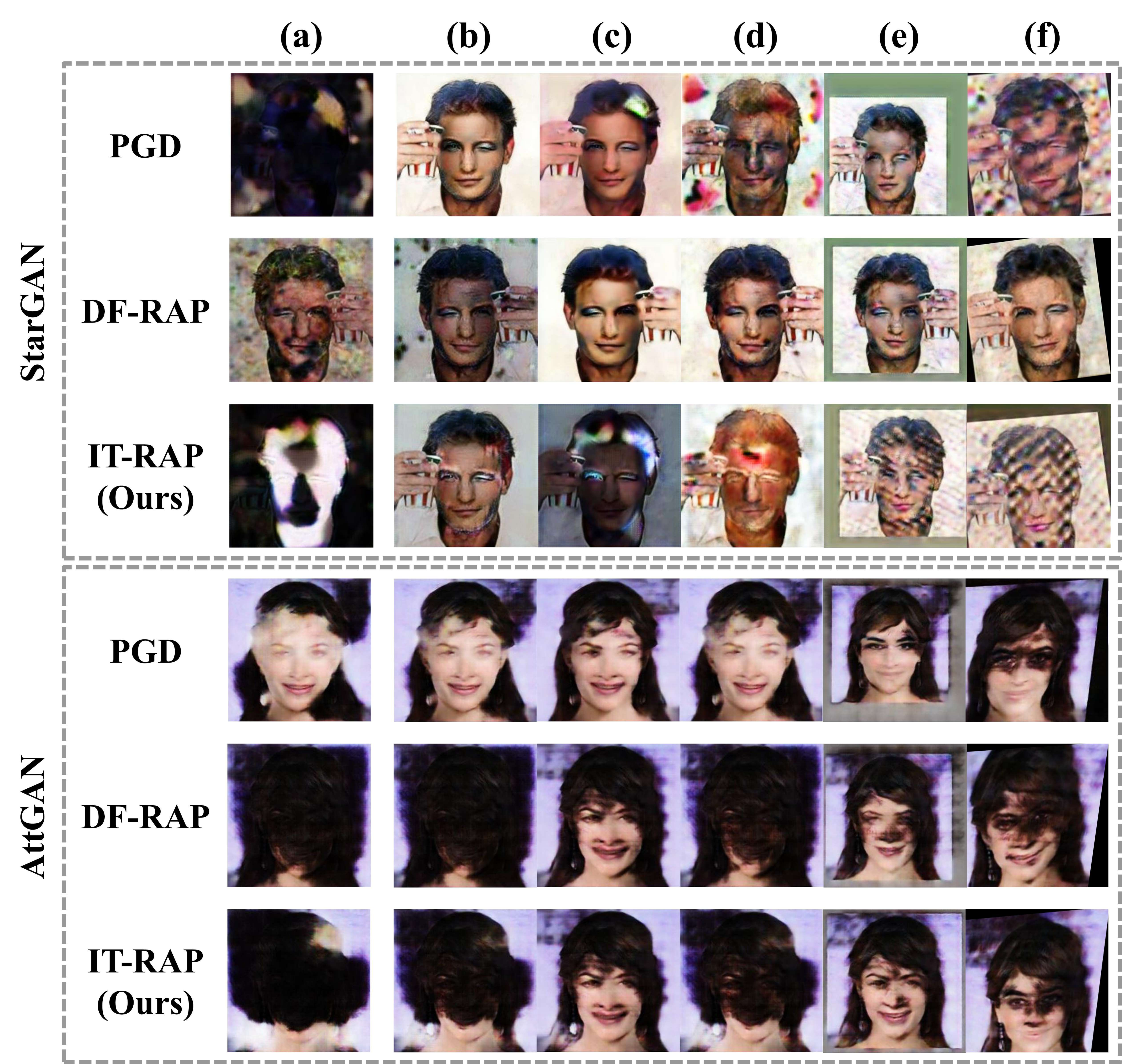}
        \caption{CelebA dataset.}
        \label{fig:CelebA_visual_result}
    \end{subfigure}
    \hspace{0.01\textwidth}
    \begin{subfigure}[t]{0.45\textwidth}
        \centering
        \includegraphics[width=\linewidth]{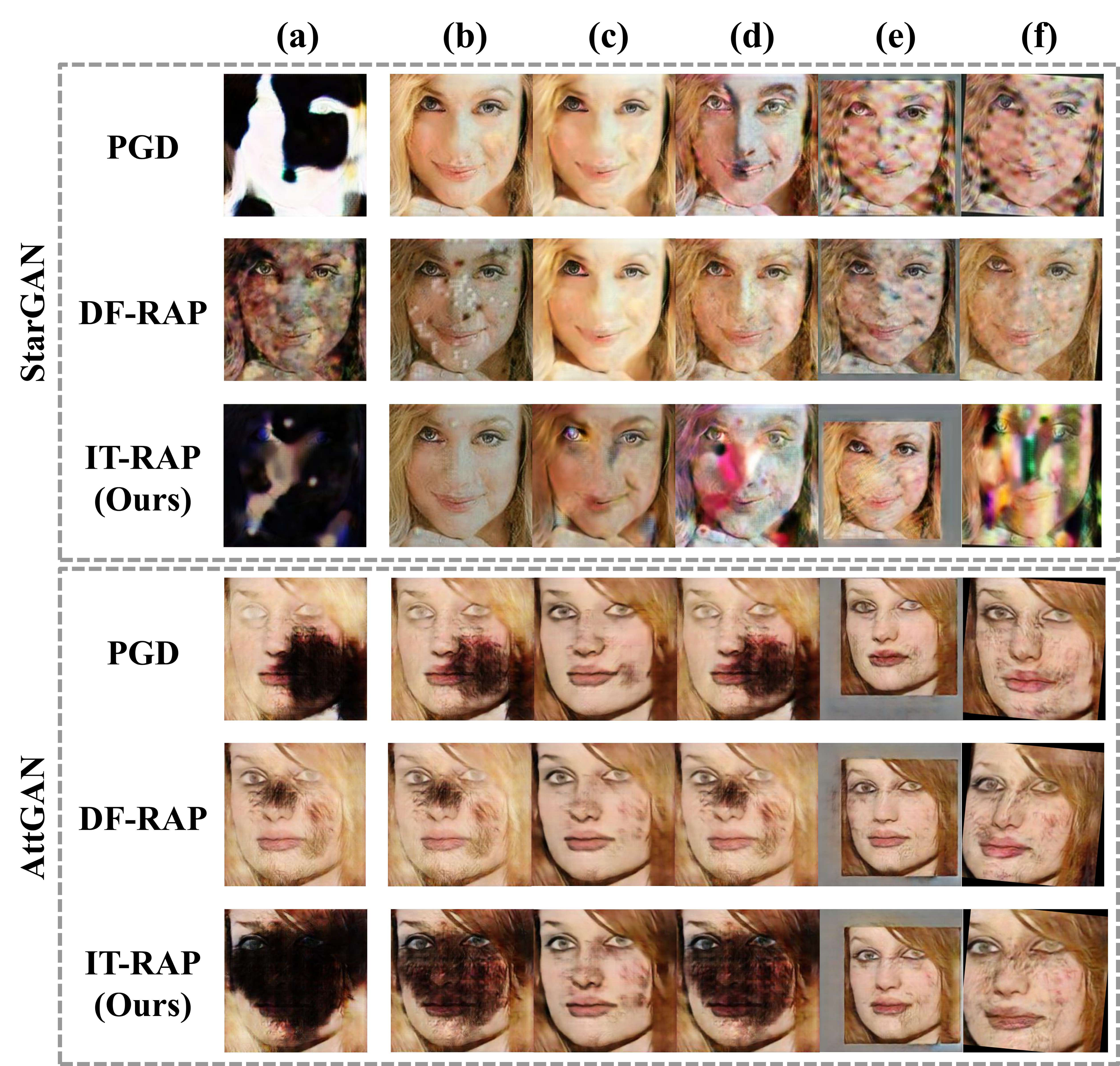}
        \caption{MAAD-Face dataset.}
        \label{fig:MAAD_visual_result}
    \end{subfigure}
    \caption{Visual outputs from adversarial input images, by StarGAN and AttGAN on the CelebA and MAAD-Face datasets.}
    \label{fig:visual_result}
\end{figure*}

Table~\ref{tab:comparison_table_effectiveness} shows the overall inference results, while Figure~\ref{fig:visual_result} shows the visual representation of the three schemes using both datasets.
Each subfigure displays the output from the adversarial input: (a) is without image transformation, while (b-f) correspond to the five image transformation methods in Table~\ref{tab:comparison_table_effectiveness}, respectively.
These five image transformations include JPEG compression and the top four methods from the NIPS 2017 Adversarial Attacks and Defenses Competition~\cite{kurakin2018adversarial}. 
As shown in the Table~\ref{tab:comparison_table_effectiveness}, \ITRAP generally performs the best across different datasets, target models, and image transformation methods, while DF-RAP outperforms \ITRAP for JPEG compression as it specifically targets JPEG compression.

\subsubsection{StarGAN}
\ITRAP outperforms PGD across all datasets and image transformations.
Regarding L2 error, \ITRAP surpasses PGD on the CelebA and MAAD-Face datasets without image transformations (2.43\% and 0.61\%, respectively), and with an average of five transformations (13.19\% and 44.97\%, respectively).
This is because PGD only applies perturbations in the spatial domain, restricting its effectiveness.
However, as \ITRAP applies perturbations across both the spatial and frequency domains using an RL agent, it shows robustness against various image transformations.
While PGD generally performs worse, it shows especially low performance under JPEG compression (1\% ASR in both datasets).
This is because when PGD attacks StarGAN by applying perturbations in the spatial domain, it tends to target high-frequency regions such as facial edges, hair strands, and wrinkles~\cite{luo2022frequency,chen2023frequency}.
Since these components are often eliminated during the quantization process in JPEG compression~\cite{das2017keeping}, the attack is neutralized, resulting in an extremely low ASR. However, as \ITRAP applies perturbations across all domains, it shows better robustness compared with PGD.

In the case of DF-RAP, \ITRAP outperforms DF-RAP across all image transformations except JPEG compression.
Regarding L2 error, \ITRAP surpasses DF-RAP on the CelebA and MAAD-Face datasets without image transformations (378.1\% and 356.08\%, respectively), and with an average of five different transformations (83.95\% and 54.73\%, respectively).
However, under JPEG compression, \ITRAP performs worse than DF-RAP by 90.59\% and 82.5\% on the CelebA and MAAD-Face datasets, respectively.
This is expected, as DF-RAP was trained specifically for this task using 30,000 JPEG-compressed images.
However, JPEG compression, which directly eliminates high-frequency components, has different characteristics than other image transformation methods~\cite{gushchin2024guardians}.
This creates a trade-off between robustness to JPEG compression and other transformations, causing DF-RAP to underperform compared with \ITRAP in those other scenarios.

\subsubsection{AttGAN}
Similar to the results with StarGAN, \ITRAP outperforms PGD.
Regarding L2 error, \ITRAP surpasses PGD on the CelebA and MAAD-Face datasets without image transformations (54.05\% and 4.17\%, respectively), and with an average of five transformations (126.80\% and 32.71\%, respectively).
PGD performs worse on AttGAN than on StarGAN for all transformations except JPEG compression and median smoothing. 
This is because the AttGAN architecture is more vulnerable to perturbations in mid and low frequency domains.
As a result, the gradients that PGD calculates for AttGAN are naturally concentrated in these frequencies, making the attack effective against JPEG compression and median smoothing but weaker against other transformations.

In the case of DF-RAP, the results follow a slightly different pattern compared to those with StarGAN. Regarding L2 error, \ITRAP surpasses DF-RAP on the CelebA and MAAD-Face datasets without image transformations (59.24\% and 69.96\%, respectively), and with an average of five transformations (17.23\% and 26.55\%, respectively).
The extent of improvement in AttGAN is less than that of StarGAN.
This is because \ITRAP focuses more on JPEG compression than other image transformations in AttGAN unlike in StarGAN.
However, while \ITRAP performs worse in StarGAN under JPEG compression, it still outperforms DF-RAP in AttGAN by 9.34\% on CelebA and 20.16\% on MAAD-Face.

In addition, the performance of DF-RAP on the AttGAN model with median smoothing is exceptionally high, mirroring its strong results against JPEG compression by achieving a 100\% ASR on both the CelebA and MAAD-Face datasets. 
This performance is particularly noteworthy when compared to the significantly lower 34\% and 52\% ASR recorded on the StarGAN model under the same conditions.
This is  because of a key alignment.
AttGAN is vulnerable to the mid and low frequency perturbations that median smoothing preserves. 
Because DF-RAP is optimized for the similar high frequency removal in JPEG compression, it remains effective in this scenario as well~\cite{xie2019feature}. 
For this reason, its performance is comparatively poor on StarGAN, which is vulnerable to high-frequency perturbations.
Even under these conditions, \ITRAP demonstrates strong robustness, achieving an ASR of 99\% to 100\%.

In general, \ITRAP achieves an average ASR of 64.5\% (across six conditions, including the no-transformation case), compared to 57.29\% for PGD and 55.5\% for DF-RAP.
\ITRAP demonstrates robustness against image transformations, even though it uses only 500 training images, whereas DF-RAP relies on 30,000 specially generated images for JPEG compression. 
This highlights its efficiency with significantly less data.

\subsection{Imperceptibility Evaluation}
To evaluate imperceptibility, \ITRAP is compared with five approaches: PGD, Only Low, Only Mid, Only High, and DF-RAP.
The `Only' ablation baselines are used to compare schemes that target specific frequency components.

\begin{table}[t]
\centering
\resizebox{\columnwidth}{!}{
\renewcommand{\arraystretch}{0.9}
\begin{tabular}{llccc}
\hline
\footnotesize
\makecell{\textbf{Target} \\ \textbf{Model}} & \textbf{Approach} & \textbf{PSNR (↑)} & \textbf{SSIM (↑)} & \textbf{LPIPS (↓)} \\
\hline
\multirow{7}{*}{StarGAN} 
    & PGD & 35.50 & 0.7912 & 0.1553 \\
    \cline{2-5}
    & Only Low & 41.05 & 0.9897 & 0.0715 \\
    \cline{2-5}
    & Only Mid & 40.99 & 0.9567 & 0.0691 \\
    \cline{2-5}
    & Only High & \textbf{44.47} & \textbf{0.9912} & \textbf{0.0303} \\
    \cline{2-5}
    & DF-RAP & 35.08 & 0.7923 & 0.2295 \\
    \cline{2-5}
    & \makecell[c]{\ITRAP \\ (Ours)} & 35.31 & 0.8030 & 0.1483 \\
\hline
\hline
\multirow{7}{*}{AttGAN} 
    & PGD & 37.44 & 0.8850 & 0.1508 \\
    \cline{2-5}
    & Only Low & \textbf{39.80} & \textbf{0.9662} & 0.1041 \\
    \cline{2-5}
    & Only Mid & 36.16 & 0.8658 & 0.1514 \\
    \cline{2-5}
    & Only High & 37.51 & 	0.9018 & \textbf{0.1032} \\
    \cline{2-5}
    & DF-RAP & 34.52 & 0.8177 & 0.2303 \\
    \cline{2-5}
    & \makecell[c]{\ITRAP \\ (Ours)} & 34.30 & 0.8054 & 0.2296 \\
\hline
\end{tabular}
}
\caption{Imperceptibility using CelebA dataset.}
\label{tab:imperceptibility_CelebA}
\end{table}

Table~\ref{tab:imperceptibility_CelebA} shows that `Only High' achieved the lowest LPIPS for both StarGAN and AttGAN on the CelebA dataset.
This is because perturbations in the high-frequency domain can enhance imperceptibility, given that high-frequency components primarily represent object edges, which are less perceptible to the human visual system (HVS)~\cite{luo2022frequency}.
Compared to DF-RAP and \ITRAP, PGD achieves higher PSNR.
To handle image transformations, both DF-RAP and \ITRAP generate effective perturbations at the cost of reduced imperceptibility.
Despite this reduction, several studies have reported that when the PSNR exceeds 30 dB, the perturbations are typically not visually noticeable to the human eye~\cite{dzhanashia2025robust,aljughaiman2026optimization}.
This suggests that attack effectiveness can be improved by increasing the perturbation magnitude (and thus sacrificing a degree of imperceptibility) while still maintaining acceptable visual quality.

\section{Limitation}

\noindent\textbf{Model Performance and Generalization }
\ITRAP has two main limitations related to model performance. First, while \ITRAP shows robust performance, its evaluation has been limited to a narrow set of deepfake models and should be extended to verify its generalizability~\cite{seow2022comprehensive,nguyen2024deepfake}. Second, the effectiveness of \ITRAP varies across target model architectures. For future work, we plan to address this variance to improve transferability in a black-box setting.

\section{Conclusion}

\vspace{-.1cm}

In this paper, we proposed \ITRAP, an RL-based framework that applies adversarial perturbations that are robust to common image transformations by considering both spatial and frequency domains. Our evaluation shows that \ITRAP demonstrates robustness across various image transformations compared to the existing SOTA scheme.

\clearpage
\bibliographystyle{named}
\bibliography{ijcai26}

@article{juefei2022countering,
  title={Countering malicious deepfakes: Survey, battleground, and horizon},
  author={Juefei-Xu, Felix and Wang, Run and Huang, Yihao and Guo, Qing and Ma, Lei and Liu, Yang},
  journal={International journal of computer vision},
  volume={130},
  number={7},
  pages={1678--1734},
  year={2022},
  publisher={Springer}
}

@article{liu2025generative,
  title={Generative AI model privacy: a survey},
  author={Liu, Yihao and Huang, Jinhe and Li, Yanjie and Wang, Dong and Xiao, Bin},
  journal={Artificial Intelligence Review},
  volume={58},
  number={1},
  pages={1--47},
  year={2025},
  publisher={Springer}
}

@article{gambin2024deepfakes,
  title={Deepfakes: Current and future trends},
  author={Gamb{\'\i}n, {\'A}ngel Fern{\'a}ndez and Yazidi, Anis and Vasilakos, Athanasios and Haugerud, H{\aa}rek and Djenouri, Youcef},
  journal={Artificial Intelligence Review},
  volume={57},
  number={3},
  pages={64},
  year={2024},
  publisher={Springer}
}

@article{kim2025selfi,
  title={SELFI: Selective Fusion of Identity for Generalizable Deepfake Detection},
  author={Kim, Younghun and Jang, Minsuk and Kwon, Myung-Joon and Lee, Wonjun and Kim, Changick},
  journal={arXiv preprint arXiv:2506.17592},
  year={2025}
}

@article{jang2025detecting,
  title={Detecting AI-Generated Images via Contextual Anomaly Estimation in Masked AutoEncoders},
  author={Jang, Minsuk and Jeong, Hyunseo and Son, Minseok and Kim, Changick},
  journal={arXiv preprint arXiv:2511.06325},
  year={2025}
}

@inproceedings{van2023anti,
  title={Anti-dreambooth: Protecting users from personalized text-to-image synthesis},
  author={Van Le, Thanh and Phung, Hao and Nguyen, Thuan Hoang and Dao, Quan and Tran, Ngoc N and Tran, Anh},
  booktitle={Proceedings of the IEEE/CVF International Conference on Computer Vision},
  pages={2116--2127},
  year={2023}
}

@article{goodfellow2014explaining,
  title={Explaining and harnessing adversarial examples},
  author={Goodfellow, Ian J and Shlens, Jonathon and Szegedy, Christian},
  journal={arXiv preprint arXiv:1412.6572},
  year={2014}
}

@article{madry2017towards,
  title={Towards deep learning models resistant to adversarial attacks},
  author={Madry, Aleksander and Makelov, Aleksandar and Schmidt, Ludwig and Tsipras, Dimitris and Vladu, Adrian},
  journal={arXiv preprint arXiv:1706.06083},
  year={2017}
}

@inproceedings{dong2018boosting,
  title={Boosting adversarial attacks with momentum},
  author={Dong, Yinpeng and Liao, Fangzhou and Pang, Tianyu and Su, Hang and Zhu, Jun and Hu, Xiaolin and Li, Jianguo},
  booktitle={Proceedings of the IEEE conference on computer vision and pattern recognition},
  pages={9185--9193},
  year={2018}
}

@article{seow2022comprehensive,
  title={A comprehensive overview of Deepfake: Generation, detection, datasets, and opportunities},
  author={Seow, Jia Wen and Lim, Mei Kuan and Phan, Rapha{\"e}l CW and Liu, Joseph K},
  journal={Neurocomputing},
  volume={513},
  pages={351--371},
  year={2022},
  publisher={Elsevier}
}

@article{nguyen2024deepfake,
  title={Deepfake generation and proactive deepfake defense: A comprehensive survey},
  author={Nguyen-Le, Hong-Hanh and Tran, Van-Tuan and Nguyen, Dinh-Thuc and Le-Khac, Nhien-An},
  journal={Authorea Preprints},
  year={2024},
  publisher={Authorea}
}

@article{akhtar2023deepfakes,
  title={Deepfakes generation and detection: A short survey},
  author={Akhtar, Zahid},
  journal={Journal of Imaging},
  volume={9},
  number={1},
  pages={18},
  year={2023},
  publisher={MDPI}
}

@inproceedings{majumdar2019evading,
  title={Evading face recognition via partial tampering of faces},
  author={Majumdar, Puspita and Agarwal, Akshay and Singh, Richa and Vatsa, Mayank},
  booktitle={Proceedings of the IEEE/CVF Conference on Computer Vision and Pattern Recognition Workshops},
  pages={0--0},
  year={2019}
}

@article{guo2018low,
  title={Low frequency adversarial perturbation},
  author={Guo, Chuan and Frank, Jared S and Weinberger, Kilian Q},
  journal={arXiv preprint arXiv:1809.08758},
  year={2018}
}

@misc{sharma:19,
  author        = "Sharma, Yash and Ding, Gavin Weiguang and Brubaker, Marcus",
  title         = "{On the Effectiveness of Low Frequency Perturbations}",
  year          = "2019",
  archivePrefix = "arXiv",
  eprint        = "1903.00073",
  note          = "Preprint",
  url           = "https://arxiv.org/abs/1903.00073"
}

@article{yin2019fourier,
  title={A fourier perspective on model robustness in computer vision},
  author={Yin, Dong and Gontijo Lopes, Raphael and Shlens, Jon and Cubuk, Ekin Dogus and Gilmer, Justin},
  journal={Advances in Neural Information Processing Systems},
  volume={32},
  year={2019}
}

@inproceedings{liu2019geometry,
  title={A geometry-inspired decision-based attack},
  author={Liu, Yujia and Moosavi-Dezfooli, Seyed-Mohsen and Frossard, Pascal},
  booktitle={Proceedings of the IEEE/CVF International Conference on Computer Vision},
  pages={4890--4898},
  year={2019}
}

@article{segalis2020ogan,
  title={OGAN: Disrupting deepfakes with an adversarial attack that survives training},
  author={Segalis, Eran and Galili, Eran},
  journal={arXiv preprint arXiv:2006.12247},
  year={2020}
}

@inproceedings{anshumaan2020wavetransform,
  title={Wavetransform: Crafting adversarial examples via input decomposition},
  author={Anshumaan, Divyam and Agarwal, Akshay and Vatsa, Mayank and Singh, Richa},
  booktitle={Computer Vision--ECCV 2020 Workshops: Glasgow, UK, August 23--28, 2020, Proceedings, Part I 16},
  pages={152--168},
  year={2020},
  organization={Springer}
}

@inproceedings{shamsabadi2020colorfool,
  title={Colorfool: Semantic adversarial colorization},
  author={Shamsabadi, Ali Shahin and Sanchez-Matilla, Ricardo and Cavallaro, Andrea},
  booktitle={Proceedings of the IEEE/CVF conference on computer vision and pattern recognition},
  pages={1151--1160},
  year={2020}
}

@inproceedings{ruiz:20,
  author    = "Ruiz, Nataniel and Bargal, Sarah Adel and Sclaroff, Stan",
  title     = "{Disrupting Deepfakes: Adversarial Attacks Against Conditional Image Translation Networks and Facial Manipulation Systems}",
  booktitle = "Computer Vision -- ECCV 2020 Workshops",
  pages     = "236--251",
  year      = "2020",
  address   = "Glasgow, UK",
  publisher = "Springer"
}

@inproceedings{jia:22,
  author    = "Jia, Shuai and Ma, Chao and Yao, Taiping and Yin, Bangjie and Ding, Shouhong and Yang, Xiaokang",
  title     = "{Exploring Frequency Adversarial Attacks for Face Forgery Detection}",
  booktitle = "Proceedings of the IEEE/CVF Conference on Computer Vision and Pattern Recognition (CVPR)",
  pages     = "4103--4112",
  year      = 2022,
  publisher = "IEEE"
}

@article{dong2023restricted,
  title={Restricted black-box adversarial attack against deepfake face swapping},
  author={Dong, Junhao and Wang, Yuan and Lai, Jianhuang and Xie, Xiaohua},
  journal={IEEE Transactions on Information Forensics and Security},
  volume={18},
  pages={2596--2608},
  year={2023},
  publisher={IEEE}
}

@article{qu:24,
  author    = "Qu, Zuomin and Xi, Zuping and Lu, Wei and Luo, Xiangyang and Wang, Qian and Li, Bin",
  title     = "{DF-RAP: A Robust Adversarial Perturbation for Defending Against Deepfakes in Real-World Social Network Scenarios}",
  journal   = "IEEE Transactions on Information Forensics and Security",
  year      = 2024,
  publisher = "IEEE"
}

@article{wang2004image,
  title={Image quality assessment: from error visibility to structural similarity},
  author={Wang, Zhou and Bovik, Alan C and Sheikh, Hamid R and Simoncelli, Eero P},
  journal={IEEE transactions on image processing},
  volume={13},
  number={4},
  pages={600--612},
  year={2004},
  publisher={IEEE}
}

@inproceedings{zhang2018unreasonable,
  title={The unreasonable effectiveness of deep features as a perceptual metric},
  author={Zhang, Richard and Isola, Phillip and Efros, Alexei A and Shechtman, Eli and Wang, Oliver},
  booktitle={Proceedings of the IEEE conference on computer vision and pattern recognition},
  pages={586--595},
  year={2018}
}

@inproceedings{luo2022frequency,
  title={Frequency-driven imperceptible adversarial attack on semantic similarity},
  author={Luo, Cheng and Lin, Qinliang and Xie, Weicheng and Wu, Bizhu and Xie, Jinheng and Shen, Linlin},
  booktitle={Proceedings of the IEEE/CVF conference on computer vision and pattern recognition},
  pages={15315--15324},
  year={2022}
}

@article{dzhanashia2025robust,
  title={Robust image watermarking for diverse channels with template-forming neural network},
  author={Dzhanashia, Kristina and Evsutin, Oleg},
  journal={Applied Soft Computing},
  pages={114125},
  year={2025},
  publisher={Elsevier}
}

@article{aljughaiman2026optimization,
  title={Optimization-driven steganographic system based on fused maps and blowfish encryption},
  author={Aljughaiman, Ahmed and Alrawashdeh, Rana},
  journal={Scientific Reports},
  year={2026},
  publisher={Nature Publishing Group UK London}
}

@article{chen2023frequency,
  title={Frequency constraint-based adversarial attack on deep neural networks for medical image classification},
  author={Chen, Fang and Wang, Jian and Liu, Han and Kong, Wentao and Zhao, Zhe and Ma, Longfei and Liao, Hongen and Zhang, Daoqiang},
  journal={Computers in biology and medicine},
  volume={164},
  pages={107248},
  year={2023},
  publisher={Elsevier}
}

@article{goodfellow2014generative,
  title={Generative adversarial nets},
  author={Goodfellow, Ian J and Pouget-Abadie, Jean and Mirza, Mehdi and Xu, Bing and Warde-Farley, David and Ozair, Sherjil and Courville, Aaron and Bengio, Yoshua},
  journal={Advances in neural information processing systems},
  volume={27},
  year={2014}
}

@inproceedings{choi2018stargan,
  title={Stargan: Unified generative adversarial networks for multi-domain image-to-image translation},
  author={Choi, Yunjey and Choi, Minje and Kim, Munyoung and Ha, Jung-Woo and Kim, Sunghun and Choo, Jaegul},
  booktitle={Proceedings of the IEEE conference on computer vision and pattern recognition},
  pages={8789--8797},
  year={2018}
}

@article{he2019attgan,
  title={Attgan: Facial attribute editing by only changing what you want},
  author={He, Zhenliang and Zuo, Wangmeng and Kan, Meina and Shan, Shiguang and Chen, Xilin},
  journal={IEEE transactions on image processing},
  volume={28},
  number={11},
  pages={5464--5478},
  year={2019},
  publisher={IEEE}
}

@inproceedings{kim2022diffusionclip,
  title={Diffusionclip: Text-guided diffusion models for robust image manipulation},
  author={Kim, Gwanghyun and Kwon, Taesung and Ye, Jong Chul},
  booktitle={Proceedings of the IEEE/CVF conference on computer vision and pattern recognition},
  pages={2426--2435},
  year={2022}
}

@inproceedings{parihar2025attribute,
  title={Attribute Diffusion: Diffusion Driven Diverse Attribute Editing},
  author={Parihar, Rishubh and Balaji, Prasanna and Magazine, Raghav and Vora, Sarthak and Jampani, Varun and Babu, R Venkatesh},
  booktitle={2025 IEEE/CVF Winter Conference on Applications of Computer Vision (WACV)},
  pages={3721--3731},
  year={2025},
  organization={IEEE}
}

@article{wang2022anti,
  title={Anti-forgery: Towards a stealthy and robust deepfake disruption attack via adversarial perceptual-aware perturbations},
  author={Wang, Run and Huang, Ziheng and Chen, Zhikai and Liu, Li and Chen, Jing and Wang, Lina},
  journal={arXiv preprint arXiv:2206.00477},
  year={2022}
}

@article{nadimpalli2024proactive,
  title={Proactive deepfake detection using gan-based visible watermarking},
  author={Nadimpalli, Aakash Varma and Rattani, Ajita},
  journal={ACM Transactions on Multimedia Computing, Communications and Applications},
  volume={20},
  number={11},
  pages={1--27},
  year={2024},
  publisher={ACM New York, NY}
}

@inproceedings{hessel2018rainbow,
  title={Rainbow: Combining improvements in deep reinforcement learning},
  author={Hessel, Matteo and Modayil, Joseph and Van Hasselt, Hado and Schaul, Tom and Ostrovski, Georg and Dabney, Will and Horgan, Dan and Piot, Bilal and Azar, Mohammad and Silver, David},
  booktitle={Proceedings of the AAAI conference on artificial intelligence},
  volume={32},
  number={1},
  year={2018}
}

@article{george2024edgeface,
  title={Edgeface: Efficient face recognition model for edge devices},
  author={George, Anjith and Ecabert, Christophe and Shahreza, Hatef Otroshi and Kotwal, Ketan and Marcel, S{\'e}bastien},
  journal={IEEE Transactions on Biometrics, Behavior, and Identity Science},
  volume={6},
  number={2},
  pages={158--168},
  year={2024},
  publisher={IEEE}
}

@inproceedings{liu2015deep,
  title={Deep learning face attributes in the wild},
  author={Liu, Ziwei and Luo, Ping and Wang, Xiaogang and Tang, Xiaoou},
  booktitle={Proceedings of the IEEE international conference on computer vision},
  pages={3730--3738},
  year={2015}
}

@article{terhorst2021maad,
  title={Maad-face: A massively annotated attribute dataset for face images},
  author={Terh{\"o}rst, Philipp and F{\"a}hrmann, Daniel and Kolf, Jan Niklas and Damer, Naser and Kirchbuchner, Florian and Kuijper, Arjan},
  journal={IEEE Transactions on Information Forensics and Security},
  volume={16},
  pages={3942--3957},
  year={2021},
  publisher={IEEE}
}

@article{das2017keeping,
  title={Keeping the bad guys out: Protecting and vaccinating deep learning with jpeg compression},
  author={Das, Nilaksh and Shanbhogue, Madhuri and Chen, Shang-Tse and Hohman, Fred and Chen, Li and Kounavis, Michael E and Chau, Duen Horng},
  journal={arXiv preprint arXiv:1705.02900},
  year={2017}
}

@article{gushchin2024guardians,
  title={Guardians of image quality: Benchmarking defenses against adversarial attacks on image quality metrics},
  author={Gushchin, Alexander and Abud, Khaled and Bychkov, Georgii and Shumitskaya, Ekaterina and Chistyakova, Anna and Lavrushkin, Sergey and Rasheed, Bader and Malyshev, Kirill and Vatolin, Dmitriy and Antsiferova, Anastasia},
  journal={arXiv preprint arXiv:2408.01541},
  year={2024}
}

@inproceedings{xie2019feature,
  title={Feature denoising for improving adversarial robustness},
  author={Xie, Cihang and Wu, Yuxin and Maaten, Laurens van der and Yuille, Alan L and He, Kaiming},
  booktitle={Proceedings of the IEEE/CVF conference on computer vision and pattern recognition},
  pages={501--509},
  year={2019}
}

@incollection{kurakin2018adversarial,
  title={Adversarial attacks and defences competition},
  author={Kurakin, Alexey and Goodfellow, Ian and Bengio, Samy and Dong, Yinpeng and Liao, Fangzhou and Liang, Ming and Pang, Tianyu and Zhu, Jun and Hu, Xiaolin and Xie, Cihang and others},
  booktitle={The NIPS'17 Competition: Building Intelligent Systems},
  pages={195--231},
  year={2018},
  publisher={Springer}
}

@inproceedings{athalye2018synthesizing,
  title={Synthesizing robust adversarial examples},
  author={Athalye, Anish and Engstrom, Logan and Ilyas, Andrew and Kwok, Kevin},
  booktitle={International conference on machine learning},
  pages={284--293},
  year={2018},
  organization={PMLR}
}

\end{document}